\documentclass[10pt,twocolumn,letterpaper]{article}

\usepackage[pagenumbers]{cvpr} % To force page numbers, e.g. for an arXiv version

\usepackage{comment}
\usepackage{subcaption}
\usepackage{cuted}

\usepackage{xcolor}
\usepackage{listings}
\usepackage{tcolorbox}
\tcbuselibrary{listings,breakable,skins}

\definecolor{promptqwen}{HTML}{315A9B}
\definecolor{promptdeepseek}{HTML}{5865A8}
\definecolor{promptneutral}{HTML}{52616B}
\newcounter{prompt}
\renewcommand{\theprompt}{\arabic{prompt}}
\newtcblisting{promptbox}[4][]{%
  enhanced,
  breakable,
  listing only,
  listing engine=listings,
  colback=#3!3!white,
  colframe=#3,
  colbacktitle=#3!10!white,
  coltitle=black,
  fonttitle=\small\bfseries,
  phantom={\refstepcounter{prompt}},
  title={Prompt~\theprompt: #2\hfill{\normalfont\footnotesize #4}},
  boxrule=0.5pt,
  arc=1.5mm,
  left=2mm,right=2mm,top=1.5mm,bottom=1.5mm,
  before skip=8pt,after skip=8pt,
  listing options={%
    language={},
    basicstyle=\ttfamily\tiny,
    columns=fullflexible,
    keepspaces=true,
    showstringspaces=false,
    breaklines=true,
    breakatwhitespace=false,
    breakautoindent=false,
    breakindent=0pt,
    tabsize=2,
    escapeinside={@}{@}
  },
  #1
}

\usepackage{xcolor}
\usepackage{colortbl}
\usepackage[export]{adjustbox}
\usepackage{siunitx}
\usepackage{stfloats}
\usepackage{multirow}
\usepackage{placeins}
\usepackage{adjustbox}

\usepackage{placeins}

\definecolor{cvprblue}{rgb}{0.21,0.49,0.74}
\usepackage[pagebackref,breaklinks,colorlinks,allcolors=cvprblue]{hyperref}

\def\confName{CVPR}
\def\confYear{2027}

\title{PunctumOmni: An Evidence-Centric Audiovisual Question Answering Dataset for Temporally Grounded Omni-MLLMs}
\author{Abduljalil Radman
\quad
 Iram Fatima Aulakh
\quad Ines Riahi
\quad Zixin Guo
\quad Jorma Laaksonen\\
Department of Computer Science, Aalto University, Finland\\
{\tt\small \{abduljalil.saif, iram.aulakh, ines.riahi, zixin.guo, jorma.laaksonen\}@aalto.fi}\\
\url{https://github.com/abdurad/PunctumOmni}}

\begin{document}
\maketitle
\begin{strip}
\vspace{-45pt}
\centering
\captionsetup{type=figure,hypcap=false}

\begin{minipage}[c]{.31\linewidth}
  \centering
  \includegraphics[width=\linewidth]{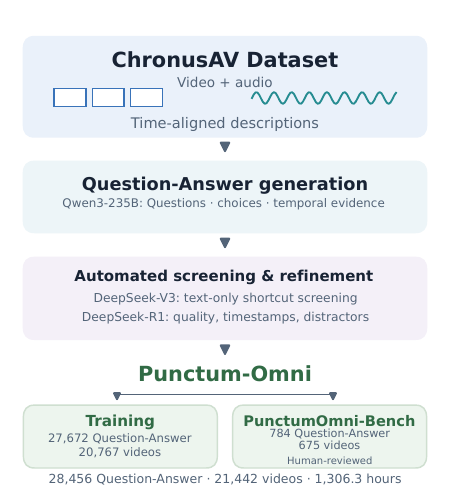}
  \subcaption{Dataset construction}
  \label{fig:teaser-a}
\end{minipage}
\hfill \(\blacktriangleright\) \hfill
\begin{minipage}[c]{.31\linewidth}
  \centering
  \includegraphics[width=\linewidth]{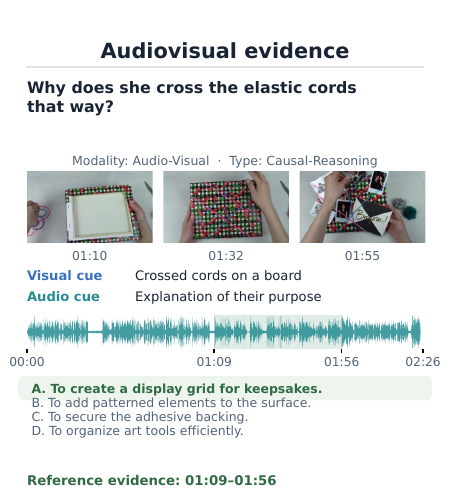}
  \subcaption{Punctum-Omni example}
  \label{fig:teaser-b}
\end{minipage}
\hfill \(\blacktriangleright\) \hfill
\begin{minipage}[c]{.31\linewidth}
  \centering
  \includegraphics[width=\linewidth]{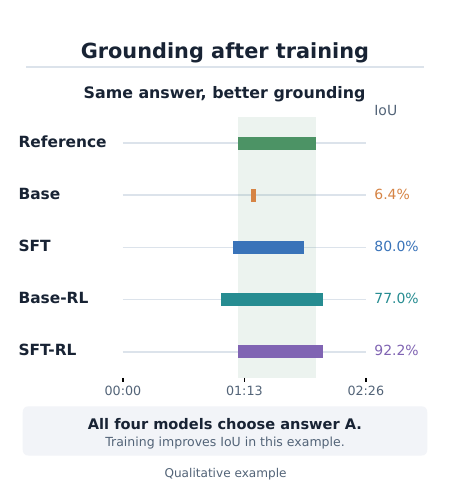}
  \subcaption{Evidence prediction}
  \label{fig:teaser-c}
\end{minipage}

\caption{\textbf{PunctumOmni}: grounding answers in audiovisual evidence.
Omni-MLLMs can answer correctly while failing to ground their answers in supporting evidence, motivating explicit temporal evidence supervision.}
\label{fig:teaser}
\end{strip}
\begin{abstract}
Correct answers alone do not establish whether omni-modal large language models (omni-MLLMs) identify the audiovisual evidence supporting their predictions. We introduce \textbf{PunctumOmni}, a dataset constructed entirely with open-weight models that provides explicit supervision for temporal evidence grounding and answer prediction, together with \textbf{PunctumOmni-Bench}, a human-reviewed benchmark that jointly challenges both capabilities. Using the PunctumOmni dataset, we also develop PunctumOmni models through supervised fine-tuning (SFT) of Qwen2.5-Omni, Qwen3-Omni, and MiniCPM-o-4.5, and reinforcement learning (RL) of Qwen2.5-Omni, improving temporal evidence grounding and joint answer--evidence performance. On PunctumOmni-Bench, our Qwen2.5-Omni-based PunctumOmni model trained with SFT followed by RL achieves 38.02\% mIoU, improving temporal evidence grounding by 29.93 percentage points over the base model and surpassing Gemini-2.5-Pro and Gemini-3.5-Flash by 13.41 and 5.27 percentage points, respectively. Extensive evaluations on external benchmarks demonstrate temporal grounding transfer and gains in answer accuracy. PunctumOmni-Bench remains challenging, with the best evaluated model achieving only 38.02\% mIoU.

\end{abstract}

\section{Introduction}
\label{sec:intro}

Audiovisual question answering (AVQA) requires a model to reason over what is seen and heard in a video~\cite{riahi2025valor32k,hong2026worldsense,zhou2025dailyomni,chen2026futureomni}. Yet predicting the correct answer does not show whether the model has accurately grounded the moments that support the answer. A model may arrive at the correct answer from a broad context or partial cues while failing to find the relevant evidence in timestamps, as shown in~\cref{fig:teaser-c}. This gap matters especially for temporal order, causal reasoning, and relational reasoning questions that depend on evidence unfolding across audio and visual streams. Hence, reliable AVQA calls for omni-modal large language models (omni-MLLMs) that identify supporting temporal evidence before answering, with grounding and answer accuracy assessed jointly.

Recent training datasets support training for both AVQA~\cite{cai2026omnivideo100k} and video temporal grounding~\cite{zhang2026timelens}. These contributions show that training data can improve AVQA and strengthen video temporal grounding in multimodal large language models (MLLMs). However, these works leave the joint setting open: identifying supporting temporal evidence before predicting the answer remains underexplored in audiovisual question answering. Evidence-grounded benchmarks~\cite{chen2025cgbench,xiao2024nextgqa} underscore this requirement: joint metrics credit a response only when it answers correctly and its predicted temporal interval sufficiently overlaps the reference evidence. Yet such joint evaluation remains limited in AVQA: these benchmarks assess grounding primarily against visual evidence, without explicitly measuring whether audio supports the answer.

In this paper, we present the \textbf{PunctumOmni} dataset, comprising 27,672 training multiple-choice question--answer pairs with supporting temporal evidence for grounded AVQA, and \textbf{PunctumOmni-Bench}, a human-reviewed benchmark of 784 questions that challenges omni-MLLMs to jointly identify supporting temporal evidence and predict correct answers. The name \emph{Punctum} evokes a point in time, emphasizing the temporal evidence supporting an answer, while \emph{Omni} reflects the use of both visual and auditory modalities. Our experiments expose a clear gap between answer correctness and evidence grounding, and show that training on PunctumOmni substantially improves temporal grounding (\cref{fig:teaser-c}). 
Our core contributions are: 

\begin{enumerate}
\item We present PunctumOmni, to our knowledge the first dataset designed to advance evidence-grounded AVQA in omni-MLLMs. % through joint temporal evidence and answer supervision. 
We also provide PunctumOmni-Bench, a human-reviewed benchmark challenging omni-MLLMs to identify the temporal evidence supporting their answer predictions.

\item We develop PunctumOmni models by adapting existing omni-MLLMs with an evidence-before-answer supervised fine-tuning (SFT) recipe, improving temporal grounding and answer accuracy, and show that subsequent reinforcement learning (RL) further strengthens grounding.

\item We extensively evaluate PunctumOmni models on external grounding and QA benchmarks, demonstrating strong temporal grounding transfer, and benchmark open- and closed-source models on PunctumOmni-Bench.

\item We will release an automated pipeline for question--answer generation, shortcut screening, and annotation refinement built entirely on open-weight models, enabling reproducible dataset construction. We will also release the training dataset,  PunctumOmni model weights, and PunctumOmni-Bench.
\end{enumerate}

\section{Related Work}
\label{sec:related_work}

\begin{table}[t]
\centering\small
\setlength{\tabcolsep}{3pt}
\caption{Comparison of our PunctumOmni with existing AVQA datasets. GS: grounding supervision; GE: grounding evaluation.}
\label{tab:avqa-dataset-comparison}
\resizebox{\linewidth}{!}{%
\begin{tabular}{@{}lllrrrcc@{}}
\toprule
Dataset & Domain & Modality & \# Videos & Avg. (s) & \# QA & GS & GE \\
\midrule
AVQA~\cite{yang2022avqa} & Open & \makebox[1em][c]{A}\makebox[1em][c]{V}\makebox[1.5em][c]{AV} & 57.0K & 10 & 57.3K & \textemdash & \textemdash \\
MUSIC-AVQA~\cite{li2022musicavqa} & Music & \makebox[1em][c]{A}\makebox[1em][c]{V}\makebox[1.5em][c]{AV} & 9.3K & 60 & 45.9K & \textemdash & \textemdash \\
MUSIC-AVQA v2.0~\cite{liu2024musicavqav2} & Music & \makebox[1em][c]{A}\makebox[1em][c]{V}\makebox[1.5em][c]{AV} & 10.5K & 60 & 53.0K & \textemdash & \textemdash \\
Pano-AVQA~\cite{yun2021panoavqa} & Panoramic & \makebox[1em][c]{\textemdash}\makebox[1em][c]{V}\makebox[1.5em][c]{AV} & 5.4K & 5 & 51.7K & \textemdash & \textemdash \\
VALOR32K-AVQA v2.0~\cite{riahi2025valor32k} & Open & \makebox[1em][c]{A}\makebox[1em][c]{V}\makebox[1.5em][c]{AV} & 28.9K & 10 & 225.5K & \textemdash & \textemdash \\
OmniVideo-100K~\cite{cai2026omnivideo100k} & Open & \makebox[1em][c]{\textemdash}\makebox[1em][c]{\textemdash}\makebox[1.5em][c]{AV} & 5.5K & 103 & 100.5K & \textemdash & \textemdash \\
\midrule
\rowcolor{blue!6}
\textbf{PunctumOmni (ours)} & Open & \makebox[1em][c]{A}\makebox[1em][c]{V}\makebox[1.5em][c]{AV} & 21.4K & 219.3 & 28.5K & $\checkmark$ & $\checkmark$ \\
\bottomrule
\end{tabular}%
}
\end{table}

\subsection{Temporal grounding benchmarks and datasets}
Existing video-oriented benchmarks incorporate temporal grounding into question answering (QA). NExT-GQA~\cite{xiao2024nextgqa} evaluates QA together with supporting temporal evidence, while CG-Bench~\cite{chen2025cgbench} assesses long-video understanding through annotated evidence intervals and clue-grounded evaluation. These benchmarks primarily emphasize visual evidence; CG-Bench reports limited benefits and occasional performance degradation from adding audio, indicating that its evaluation favors visual signals~\cite{chen2025cgbench}. 

Recently, omni-MLLM benchmarks have emphasized answer correctness across audiovisual tasks. Daily-Omni~\cite{zhou2025dailyomni}, WorldSense~\cite{hong2026worldsense}, OmniVideoBench~\cite{li2026omnivideobench}, JointAVBench~\cite{chao2026jointavbench}, and OmniVideo-Test~\cite{cai2026omnivideo100k} assess audiovisual understanding and reasoning, while FutureOmni~\cite{chen2026futureomni} focuses on anticipating future events. LVOmniBench~\cite{tao2026lvomnibench} evaluates long-video audiovisual understanding, and AVUT~\cite{yang2025avut}, VALOR32K-AVQA~\cite{riahi2025valor32k}, and MMOU~\cite{goel2026mmou} further evaluate AVQA. These benchmarks emphasize solely answer correctness rather than predicting supporting temporal evidence.

On the other hand, AVQA training datasets remain limited in temporal scope and grounding supervision. AVQA~\cite{yang2022avqa}, Pano-AVQA~\cite{yun2021panoavqa}, and VALOR32K-AVQA~\cite{riahi2025valor32k} primarily contain short clips, while MUSIC-AVQA and its extension~\cite{li2022musicavqa,liu2024musicavqav2} focus on the music domain. OmniVideo-100K~\cite{cai2026omnivideo100k} extends training to longer videos but does not provide temporal grounding supervision or evaluation. 

While drafting this paper, we became aware of concurrent benchmarks addressing audiovisual grounding. EVA-Omni~\cite{hu2026evaomni} jointly evaluates answer correctness and temporal evidence grounding, while RVG-Bench~\cite{feng2026rvgebench} evaluates reasoning-driven temporal grounding from queries requiring interpretation of audiovisual content. These efforts further motivate complementary AVQA training data that explicitly links answers to supporting temporal intervals. We introduce PunctumOmni to address this gap through a temporally annotated training dataset and a human-reviewed benchmark for joint answer--evidence evaluation. \Cref{tab:avqa-dataset-comparison} summarizes the comparison with existing datasets.

\subsection{Omni-MLLMs for temporal grounding}
Visual-only MLLMs ground textual queries in video frames, neglecting audio input. Time-R1~\cite{wang2025timer1} and VideoChat-R1~\cite{li2025videochatr1} use reinforcement learning to improve temporal grounding and spatio-temporal perception, respectively, while TimeLens~\cite{zhang2026timelens} develops generalist video temporal grounding models. 

In contrast, omni-MLLMs integrate audio and visual inputs, enabling reasoning about speech, sounds, and their relationships with visual events. General-purpose models include Qwen2.5-Omni~\cite{xu2025qwen25omni}, Qwen3-Omni~\cite{xu2025qwen3omni}, MiniCPM-o-4.5~\cite{cui2026minicpmo45}, Uni-MoE-2.0-Omni~\cite{li2025unimoe20omni}, and the proprietary Gemini-2.5-Pro~\cite{geminiteam2025gemini25} and Gemini-3.5-Flash~\cite{googledeepmind2026gemini35flash}. 

Recently, specialized efforts have introduced OmniVideo~\cite{cai2026omnivideo100k} for AVQA, ChronusOmni~\cite{chen2026chronusomni} for audiovisual temporal awareness and grounding, and the agent-based OmniAgent~\cite{xing2026omniagent} for active audiovisual perception. Building on these advances, we develop PunctumOmni models through SFT and RL training on our PunctumOmni dataset to improve temporal evidence grounding alongside answer prediction in omni-MLLMs.

\section{PunctumOmni Dataset}
\label{sec:dataset}

The PunctumOmni construction process and an example are illustrated in~\cref{fig:teaser-a} and~\cref{fig:teaser-b}, respectively.
\subsection{Data source}
\label{sec:datasource}
The PunctumOmni dataset, whose statistics are shown in \cref{fig:dataset_statistics}, is sourced from ChronusAV videos and their temporally aligned audio and visual descriptions~\cite{chen2026chronusomni}. ChronusAV sources untrimmed audiovisual videos from Panda-70M~\cite{chen2024panda70m} and obtains event-oriented segments by first detecting visual scenes and then merging semantically similar scenes into coherent event units. ChronusAV applies the same temporal boundaries to the audio track and uses Gemini-2.5-Flash~\cite{geminiteam2025gemini25} to generate visual captions for each segment, while Gemini-2.5-Pro~\cite{geminiteam2025gemini25} separately describes speech, sounds, and music from the corresponding audio. We use these segment boundaries and modality-specific descriptions as temporal references for question–answer generation in PunctumOmni.

\subsection{Question--answer generation}
\label{sec:qageneration}
We prompt Qwen3-235B-A22B-Instruct-2507~\cite{yang2025qwen3} with the segmented audio and visual descriptions of ChronusAV to generate candidate multiple-choice questions (MCQs). The generation prompt (Prompt 1; all prompts are provided in the supplementary material) covers five question types: \textit{Temporal-Order}, \textit{Causal-Reasoning}, \textit{Relational-Reasoning}, \textit{Contextual-Understanding}, and \textit{Event-Recognition}. For each video, it generates one question per category, requiring audio, visual, or audiovisual evidence; audiovisual questions must rely on both modalities. Each candidate comprises a question, four answer options, the correct option, a supporting temporal interval, category and modality labels, and an explanation grounded in the descriptions. The prompt encourages coverage across the video timeline and plausible distractors of comparable length, grammatical structure, and detail, while discouraging answer-revealing wording and superficial cues that make the correct option guessable without understanding the video content. Candidates are then checked for completeness and consistency, including required fields, option formatting, labels, and timestamp syntax, before further screening.

\subsection{Shortcut screening and annotation refinement}
\label{sec:screeing}
Generated audiovisual MCQs undergo text-only screening (Prompt 2) with DeepSeek-V3~\cite{deepseekai2024deepseekv3}, which receives only each question and its answer options, without media, captions, the correct option, or timestamps. MCQs for which the model selects the correct option are excluded; this removes nearly 80\% of candidates and reduces reliance on linguistic cues or prior world knowledge.

DeepSeek-R1~\cite{guo2025deepseekr1} is then used to perform caption-grounded quality assessment and annotation refinement. It assesses modality and category alignment and checks whether the captions support the correct answer, using the generated explanation as an auxiliary rationale (Prompt 3). Only MCQs receiving the highest quality score are retained. DeepSeek-R1 then repairs these MCQs by replacing unsupported details with broader descriptions supported by the captions and correcting question wording, answer choices, and category or modality labels; candidates whose central events lack caption support are rejected (Prompt 4). It revises the start and end timestamps to cover all caption segments needed to answer the question (Prompt 5). It also creates plausible incorrect options from other events in the captions and checks that only the correct option is supported by events within the evidence interval (Prompt 6).

\begin{figure}[t]
  \centering
  {\small
    \textcolor[HTML]{3779AE}{\rule{1em}{0.65em}}\ PunctumOmni Train
    \qquad
    \textcolor[HTML]{DE8A42}{\rule{1em}{0.65em}}\ PunctumOmni-Bench
  }\par\smallskip
  \begin{minipage}[c]{0.48\linewidth}
    \centering
    \includegraphics[width=\linewidth]{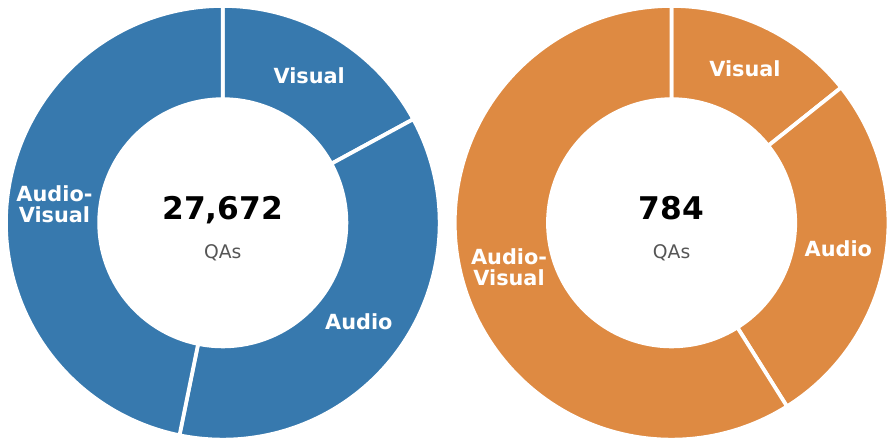}
  \end{minipage}\hfill
  \begin{minipage}[c]{0.48\linewidth}
    \centering
    \includegraphics[width=\linewidth]{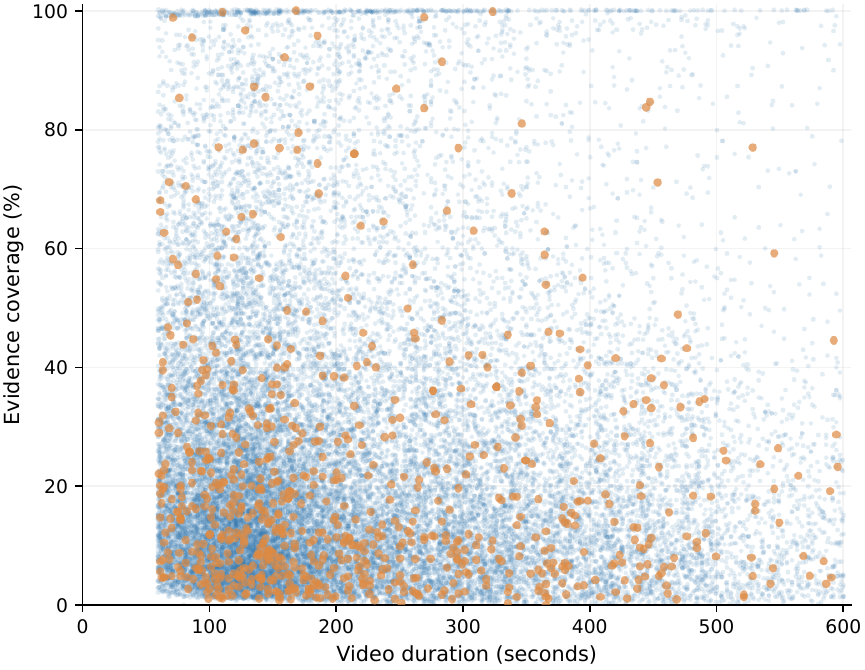}
  \end{minipage}\par
  \begin{minipage}[t]{0.48\linewidth}
    \centering
    \phantomsubcaption\label{fig:dataset_statistics_a}
    {\small (a)}
  \end{minipage}\hfill
  \begin{minipage}[t]{0.48\linewidth}
    \centering
    \phantomsubcaption\label{fig:dataset_statistics_b}
    {\small (c)}
  \end{minipage}\par\medskip
  \begin{minipage}[t]{0.48\linewidth}
    \centering
    \includegraphics[width=\linewidth,height=0.64\linewidth]{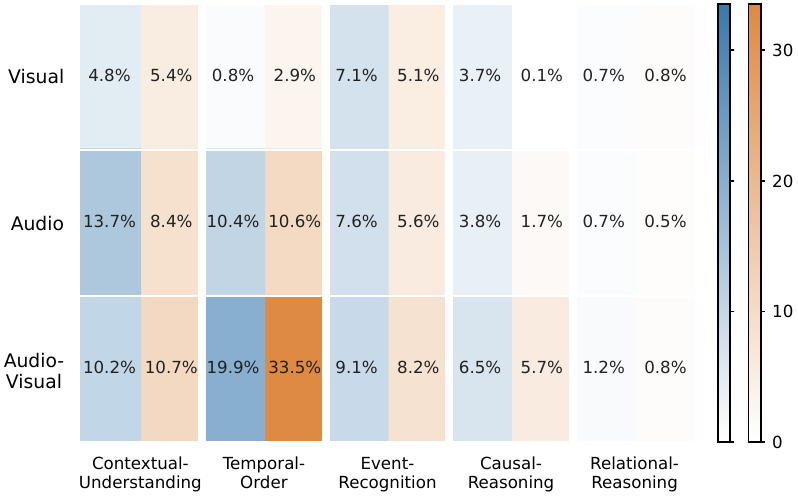}
  \end{minipage}\hfill
  \begin{minipage}[t]{0.48\linewidth}
    \centering
    \includegraphics[width=\linewidth,height=0.64\linewidth]{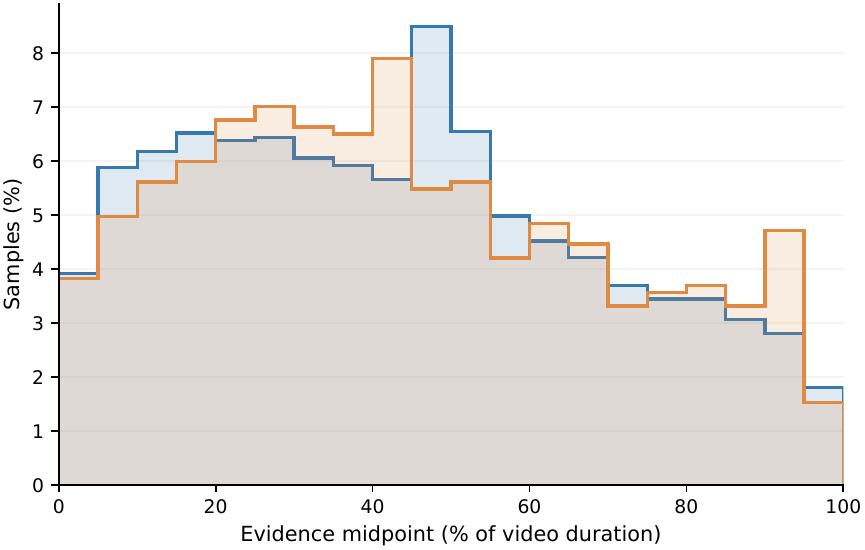}
  \end{minipage}\par
  \begin{minipage}[t]{0.48\linewidth}
    \centering
    \phantomsubcaption\label{fig:dataset_statistics_c}
    {\small (b)}
  \end{minipage}\hfill
  \begin{minipage}[t]{0.48\linewidth}
    \centering
    \phantomsubcaption\label{fig:dataset_statistics_d}
    {\small (d)}
  \end{minipage}
  \caption{PunctumOmni dataset statistics. (a) Modality distribution. (b) Question types per modality. (c) Evidence coverage versus video duration. (d) Evidence midpoint positions within videos.}
  \label{fig:dataset_statistics}
\end{figure}

\subsection{Dataset splits}
\label{sec:splits}
We preserve the original ChronusAV training and test video partitions. MCQs retained after automated screening and refinement from training videos form the PunctumOmni training set, while those retained from test videos form the candidate pool for PunctumOmni-Bench. Given the effort required for manual review, a random subset of retained test MCQs undergoes human review against the corresponding video and audio for question clarity, answer correctness and uniqueness, distractor validity, timestamp accuracy, and modality-label accuracy. Only human-reviewed MCQs form the final PunctumOmni-Bench; unreviewed candidates are excluded.

\Cref{fig:dataset_statistics} summarizes PunctumOmni’s modality composition (\cref{fig:dataset_statistics_a}), question types per modality (\cref{fig:dataset_statistics_b}), and temporal evidence distribution (\cref{fig:dataset_statistics_c,fig:dataset_statistics_d}). Evidence coverage (\cref{fig:dataset_statistics_c}) is the fraction of a video occupied by the annotated evidence interval, shown across video durations. Normalized midpoint positions (\cref{fig:dataset_statistics_d}) indicate where the evidence lies within a video, from the beginning ($0$) to the end ($1$). Additional dataset statistics, details of the human review process, and examples are provided in the supplementary materials.

\section{PunctumOmni Models}
\label{sec:Models}
The PunctumOmni dataset (\cref{sec:dataset}) provides explicit supervision for evidence-before-answer training of omni-MLLMs. We use this supervision to develop PunctumOmni models through supervised fine-tuning (SFT) and reinforcement learning (RL). %, applying RL both directly to base models and after SFT.

\subsection{Task definition}
\label{task_definition}
Let \(x=(v,a)\) denote a video \(v\) of duration \(t\) and its accompanying audio \(a\), \(q\) a question, and \(C\) the four candidate answer options. Given \((x,q,C)\), an omni-MLLM first needs to predict a supporting temporal evidence interval \(\hat{\tau}=[\hat{t}_s,\hat{t}_e]\), then an answer \(\hat{y}\in C\). The reference temporal evidence and answer are denoted by \(\tau=[t_s,t_e]\) and \(y\in C\), respectively.
%The timestamps specify absolute positions in the video, and the answer is represented by its choice letter.

\subsection{Supervised fine-tuning (SFT)}
\label{sec:evidence-sft}

Each training example pairs an audiovisual question and its candidate answer options with an evidence-before-answer target, using a template such as the following:
\begin{quote}
\scriptsize
\textbf{Input:} Video and accompanying audio\\
\textbf{Question:} \textit{[Question text]}\\
\textbf{Options:}\\
A. \textit{[Option A]}\\
B. \textit{[Option B]}\\
C. \textit{[Option C]}\\
D. \textit{[Option D]}\\
\textbf{Instruction:} First, state the evidence timestamp in
[MM:SS - MM:SS] format, then provide the correct choice letter.

\textbf{Target response:}\\
{\ttfamily Evidence: [01:20 - 01:45]\\
Answer: C}
\end{quote}
The omni-MLLM’s autoregressive decoder is trained to generate the temporal evidence interval before the answer, providing a structured supervision signal without requiring a free-form reasoning trace. Let \(z=(z_1,\ldots,z_T)\) denote the target token sequence encoding the reference evidence \(\tau\) and answer \(y\). We train models with the standard autoregressive cross-entropy objective:
\begin{equation}
\mathcal{L}_{\mathrm{SFT}}(\theta)
= -\frac{1}{T}\sum_{i=1}^{T}
\log p_\theta(z_{i}\mid x,q,C,z_{<i}).
\label{eq:crossentropy}
\end{equation}

The autoregressive objective supervises prediction of the evidence interval \(\tau\) from the audiovisual input \(x\), question \(q\), and candidate answers \(C\), followed by prediction of the answer \(y\) conditioned additionally on \(\tau\). This ordering provides explicit evidence-before-answer supervision. 

\subsection{Reinforcement learning (RL)}
\label{sec:evidence-rl}
SFT trains the model to generate the reference evidence--answer sequence in evidence-before-answer order through token-level supervision. This objective does not directly optimize the joint correctness of temporal evidence and the answer. In RL training, we complement this supervision with outcome rewards for answer correctness, temporal evidence grounding, their conjunction, and response format.

The answer reward measures whether the predicted answer matches the reference answer:
\begin{equation}
R_{\mathrm{an}}=\mathbb{1}[\hat{y}=y],
% Review correction: label moved inside its equation environment.
\label{eq:answer_r}
\end{equation}
where \(\mathbb{1}[\cdot]\) equals one when the condition holds and zero otherwise. Following Time-R1~\cite{wang2025timer1}, the evidence reward adopts timestamp-aware IoU (tIoU), combining temporal overlap with duration-normalized timestamp penalties:
\begin{equation}
R_{\mathrm{ev}}
= \mathrm{IoU}(\hat{\tau},\tau)
\cdot \left(1-\frac{|\hat{t}_s-t_s|}{t}\right)
\cdot \left(1-\frac{|\hat{t}_e-t_e|}{t}\right).
\label{eq:evidence_r}
\end{equation}
%In the implementation, each parenthesized factor is clipped at zero, and missing, unparseable, or invalid intervals receive zero evidence reward. The normalization duration is \(D=\max(D_{\mathrm{recorded}},t_e)\), accommodating reference endpoints that slightly exceed the recorded duration.

We also use a joint reward to couple evidence grounding quality with answer correctness:
\begin{equation}
R_{\mathrm{jo}}
=R_{\mathrm{an}}\cdot R_{\mathrm{ev}}.
\label{eq:joreward}
\end{equation}
In addition, we encourage adherence to the prescribed evidence--answer structure through a format reward \(R_{\mathrm{fo}}\), set to one for correctly formatted responses and zero otherwise. The overall reward is the sum of all the rewards:
\begin{equation}
\begin{aligned}
R =R_{\mathrm{an}}
     + R_{\mathrm{ev}}
    + R_{\mathrm{jo}}
     + R_{\mathrm{fo}}.
\end{aligned}
\label{eq:rewards}
\end{equation}

\section{Experiments and Results}
\label{sec:exp}
\subsection{Experimental setup}
\label{sec:setup}
We perform SFT on Qwen2.5-Omni-7B~\cite{xu2025qwen25omni}, Qwen3-Omni-30B-A3B-Instruct~\cite{xu2025qwen3omni}, and MiniCPM-o-4.5~\cite{cui2026minicpmo45} using our PunctumOmni dataset through LLaMA-Factory~\cite{zheng2024llamafactory} framework with model-specific audiovisual input templates. We update the language model and multimodal projector while keeping the vision and audio towers frozen. All models are trained for one epoch using AdamW with an effective batch size of 32, cosine learning-rate decay, and a 10\% warm-up ratio. The learning rate is \(1\cdot10^{-5}\) for Qwen2.5-Omni and MiniCPM-o-4.5, and \(5\cdot 10^{-6}\) for Qwen3-Omni. Videos are sampled at 1 frame per second, with at most 64 frames, while audio follows each model’s native preprocessing pipeline. %Additional implementation details are provided in the supplementary material.

In RL training, we further fine-tune Qwen2.5-Omni-7B on the PunctumOmni dataset using Group Relative Policy Optimization (GRPO)~\cite{shao2024deepseekmath} under two initialization settings: directly from the base model and from its SFT checkpoint. Both settings use identical rewards (\cref{eq:rewards}) and RL hyperparameters. For each input, eight responses are sampled, and their rewards are normalized within the group to obtain relative advantages. Training uses a learning rate of \(1\cdot10^{-6}\) and a clipped policy objective with a Kullback–Leibler (KL) divergence penalty weighted by \(0.01\). The language model is updated, while the vision and audio towers and the multimodal projector remain frozen.

\subsection{Benchmarking omni-MLLMs}
\label{sec:omni-mllms_bechmarking}
\Cref{tab:punctumomni-main} evaluates our PunctumOmni models and their baselines on PunctumOmni-Bench (\cref{sec:dataset}). Our models include Punctum2.5-Omni-SFT, Punctum-MiniCPM-SFT, and Punctum3-Omni-SFT, obtained by SFT from their corresponding base models, together with Punctum2.5-Omni-RL and Punctum2.5-Omni-SFT+RL, initialized from base and SFT checkpoints, respectively. %, following the training procedures in \cref{sec:Models}. 
We benchmark our models against three groups of baselines: closed-source omni models (Gemini-2.5-Pro~\cite{geminiteam2025gemini25}, Gemini-3.5-Flash~\cite{googledeepmind2026gemini35flash}), open-source visual-only models (Time-R1~\cite{wang2025timer1}, VideoChat-R1~\cite{li2025videochatr1}, TimeLens~\cite{zhang2026timelens}), and open-source omni models (ChronusOmni~\cite{chen2026chronusomni}, OmniAgent~\cite{xing2026omniagent}, OmniVideo~\cite{cai2026omnivideo100k}, and Uni-MoE-2.0-Omni~\cite{li2025unimoe20omni}). The evaluation uses answer accuracy, mean temporal intersection-over-union (mIoU), and Joint@0.5, which requires both a correct answer and evidence IoU \(\geq 0.5\).

\Cref{tab:punctumomni-main} reveals a gap between answering questions and grounding their supporting evidence. Visual-only models achieve higher mIoU than the open-source omni baselines, consistent with their grounding-oriented training, but lower answer accuracy, highlighting the difficulty of answering audiovisual questions without audio input. Joint@0.5 is unavailable for Time-R1, ChronusOmni, and OmniAgent because answering and grounding were evaluated separately following their respective protocols. TimeLens is evaluated only on grounding and OmniVideo only on answer accuracy, matching their task specializations.

\begin{table}[t]
\centering\small
\setlength{\tabcolsep}{9pt}
\caption{Performance on PunctumOmni-Bench (\%). Joint@0.5 requires both a correct answer and temporal evidence IoU $\geq 0.5$.}
\label{tab:punctumomni-main}
\resizebox{0.45\textwidth}{!}{%
%\begin{tabular}{@{}lcrrr@{}}
\begin{tabular}{@{}lc *{3}{S[table-format=2.2,table-number-alignment=center]}@{}}
\toprule
%Model & Size & Accuracy $\uparrow$ & mIoU $\uparrow$ & Joint@0.5 $\uparrow$ \\
Model & Size & {Accuracy $\uparrow$} & {mIoU $\uparrow$} & {Joint@0.5 $\uparrow$} \\
\midrule
\rowcolor{gray!15}
\multicolumn{5}{@{}l}{\textit{Closed-source: omni-modal}} \\
Gemini-2.5-Pro~\cite{geminiteam2025gemini25} & \textemdash & 70.79 & 24.61 & 17.09 \\
Gemini-3.5-Flash~\cite{googledeepmind2026gemini35flash} & \textemdash & 70.03 & 32.75 & 26.28 \\
\midrule
\rowcolor{gray!15}
\multicolumn{5}{@{}l}{\textit{Open-source: visual-only}} \\
Time-R1~\cite{wang2025timer1} & 7B & 43.24 & 18.26 & \textemdash \\
VideoChat-R1~\cite{li2025videochatr1} & 7B & 37.37 & 20.35 & 6.63 \\
TimeLens~\cite{zhang2026timelens} & 7B & \textemdash & 17.88 & \textemdash \\
\midrule
\rowcolor{gray!15}
\multicolumn{5}{@{}l}{\textit{Open-source: omni-modal}} \\
ChronusOmni~\cite{chen2026chronusomni} & \textemdash\textsuperscript{*} & 53.83 & 16.69 & \textemdash \\
OmniAgent~\cite{xing2026omniagent} & 7B & 53.19 & 13.71 & \textemdash \\
OmniVideo~\cite{cai2026omnivideo100k} & 7B & 60.20 & \textemdash & \textemdash \\
Qwen2.5-Omni~\cite{xu2025qwen25omni} & 7B & 48.09 & 8.08 & 2.93 \\
MiniCPM-o-4.5~\cite{cui2026minicpmo45} & 9B & 63.52 & 5.25 & 1.53 \\
Uni-MoE-2.0-Omni~\cite{li2025unimoe20omni} & 30B & 52.04 & 13.45 & 6.76 \\
Qwen3-Omni~\cite{xu2025qwen3omni} & 30B & 57.78 & 8.66 & 3.32 \\
\midrule
%\rowcolor{gray!15}
%\multicolumn{5}{@{}l}{\textit{Our models}} \\
\rowcolor{blue!6}
Punctum2.5-Omni-SFT & 7B & 67.35 & \underline{35.48} & 25.13 \\
\rowcolor{blue!6}
Punctum-MiniCPM-SFT & 9B & \underline{71.30} & 17.05 & 10.33 \\
\rowcolor{blue!6}
Punctum3-Omni-SFT & 30B & \textbf{74.36} & 33.17 & \textbf{27.81} \\
\midrule
\rowcolor{blue!6}
Punctum2.5-Omni-RL & 7B & 54.46 & 31.71 & 17.22 \\
\rowcolor{blue!6}
Punctum2.5-Omni-SFT+RL & 7B & 67.60 & \textbf{38.02} & \underline{27.30} \\
\bottomrule
\end{tabular}%
}
\par\smallskip
\begin{minipage}{0.45\textwidth}
\tiny
\textsuperscript{*}ChronusOmni uses a Qwen2.5-7B language backbone; the released documentation does not specify its total multimodal parameter count.
\end{minipage}
\end{table}

The PunctumOmni SFT models achieve substantial, consistent gains over their corresponding base models across all three metrics. Interestingly, both the 7B Punctum2.5-Omni-SFT and 9B Punctum-MiniCPM-SFT outperform the larger 30B Uni-MoE-2.0-Omni and Qwen3-Omni baselines across all three metrics, demonstrating that model scale alone does not ensure grounded audiovisual understanding.

Against closed-source models, Punctum2.5-Omni-SFT exceeds Gemini-3.5-Flash in mIoU by 2.73 percentage points (pp), while its accuracy and Joint@0.5 remain slightly lower. In contrast, its RL variant improves mIoU and Joint@0.5 by 2.54 and 2.17 pp, respectively, surpassing Gemini-3.5-Flash by 5.27 and 1.02 pp on these metrics. Punctum-MiniCPM-SFT outperforms both Gemini models in answer accuracy, while Punctum3-Omni-SFT outperforms both across all three metrics. RL directly from the base model also improves all metrics, but remains below the SFT+RL variant, supporting the value of SFT initialization. Overall, PunctumOmni variants occupy the best and second-best positions in every metric. 

These results demonstrate the value of PunctumOmni’s training data for both SFT and RL in improving temporal evidence grounding in omni-MLLMs. Nevertheless, PunctumOmni-Bench remains challenging: the strongest baseline grounding result, Gemini-3.5-Flash, reaches only 32.75\% mIoU, while even the best model achieves just 27.81\% Joint@0.5. 
%Agent-based OmniAgent also struggles, obtaining 53.19\% accuracy and 13.71\% mIoU. Together, these results position PunctumOmni-Bench as a demanding test of both audiovisual question answering and the temporal grounding needed to support correct answers.

\Cref{tab:grounding-benchmarks} evaluates temporal grounding transfer on video-oriented benchmarks, NExT-GQA~\cite{xiao2024nextgqa} and CG-Bench~\cite{chen2025cgbench}, and omni grounding benchmarks, EVA-Omni~\cite{hu2026evaomni} and RVG-Bench~\cite{feng2026rvgebench}, together with our PunctumOmni-Bench, using benchmark-specific metrics and audiovisual input. EVA-Omni’s Mean metric weights the average audio and visual IoU by answer correctness, jointly assessing answering and evidence grounding. Punctum3-Omni-SFT leads on NExT-GQA, EVA-Omni, and RVG-Bench, while Punctum2.5-Omni-SFT+RL achieves the highest CG-Bench score despite its challenging multiple-interval annotations. RL following SFT further improves Qwen2.5-Omni’s grounding on NExT-GQA, RVG-Bench, and PunctumOmni-Bench. These results support PunctumOmni’s training benefits beyond its own benchmark. %These results extend the findings in \cref{tab:punctumomni-main}, supporting the value of PunctumOmni training beyond its own benchmark. %Transfer nevertheless varies across architectures: SFT does not improve every model on every external benchmark.

%RL following SFT further improves Qwen2.5-Omni’s grounding on NExT-GQA, CG-Bench, RVG-Bench, and PunctumOmni-Bench, and achievs the best CG-Bench score despite its multiple-interval annotations, whereas our models predict only one interval. 
%RL following SFT further improves Qwen2.5-Omni’s grounding on NExT-GQA, RVG-Bench, and PunctumOmni-Bench. Set-level temporal IoU rewards overlap with annotated evidence while penalizing missed evidence and excess predicted duration, making this a challenging transfer setting. The evidence reward in \cref{eq:evidence_r} encourages temporal alignment with annotated evidence, providing a training signal that supports these grounding gains.

% of baseline models following model and benchmark protocols
\begin{table}[bb]
\centering\small
\setlength{\tabcolsep}{3pt}
\caption{Temporal evidence grounding across benchmarks (\%). \(\dagger\) marks our evaluations; unmarked baseline scores are taken from the corresponding model or benchmark publications. EVA-Omni Mean weights the average audio/visual IoU by answer correctness.}
\label{tab:grounding-benchmarks}
\resizebox{0.45\textwidth}{!}{%
%\begin{tabular}{@{}lrrrrr@{}}
\begin{tabular}{@{}l *{5}{S[table-format=2.2,table-number-alignment=center]}@{}}
\toprule
%Model & NExT-GQA & CG-Bench & EVA-Omni & RVG-Bench & PunctumOmni- \\
% & \cite{xiao2024nextgqa} & \cite{chen2025cgbench} & \cite{hu2026evaomni} & \cite{feng2026rvgebench} & Bench \\
% & mIoU $\uparrow$ & mIoU $\uparrow$ & Mean $\uparrow$ & mIoU $\uparrow$ & mIoU $\uparrow$ \\
Model & {NExT-GQA} & {CG-Bench} & {EVA-Omni} & {RVG-Bench} & {PunctumOmni-} \\
& {\cite{xiao2024nextgqa}}
& {\cite{chen2025cgbench}}
& {\cite{hu2026evaomni}}
& {\cite{feng2026rvgebench}}
& {Bench} \\
& {mIoU $\uparrow$} & {mIoU $\uparrow$} & {Mean $\uparrow$}
& {mIoU $\uparrow$} & {mIoU $\uparrow$} \\
\midrule
%\rowcolor{gray!15}
%\multicolumn{6}{@{}l}{\textit{Open-source: omni-modal}} \\
ChronusOmni~\cite{chen2026chronusomni} & \underline{32.61}\rlap{$^{\dagger}$} & \textemdash & \textemdash & \underline{20.80} & 16.69 \\
OmniAgent~\cite{xing2026omniagent} & \textemdash & \textemdash & \textemdash & 17.72\rlap{$^{\dagger}$} & 13.71 \\
Qwen2.5-Omni~\cite{xu2025qwen25omni} & 17.78\rlap{$^{\dagger}$} & 3.90\rlap{$^{\dagger}$} & 0.40 & 5.10 & 8.08 \\
MiniCPM-o-4.5~\cite{cui2026minicpmo45} & 25.87\rlap{$^{\dagger}$} & 0.55\rlap{$^{\dagger}$} & 0.30\rlap{$^{\dagger}$} & 11.04\rlap{$^{\dagger}$} & 5.25 \\
Uni-MoE-2.0-Omni~\cite{li2025unimoe20omni} & 19.91\rlap{$^{\dagger}$} & 1.48\rlap{$^{\dagger}$} & 0.59\rlap{$^{\dagger}$} & 14.16\rlap{$^{\dagger}$} & 13.45 \\
Qwen3-Omni~\cite{xu2025qwen3omni} & 23.44\rlap{$^{\dagger}$} & 2.20\rlap{$^{\dagger}$} & \underline{1.80} & 10.70 & 8.66 \\
\midrule
%\rowcolor{gray!15}
%\multicolumn{6}{@{}l}{\textit{PunctumOmni models (SFT)}} \\
\rowcolor{blue!6}
Punctum2.5-Omni-SFT & 19.01 & 3.84 & 1.72 & 16.96 & \underline{35.48} \\
\rowcolor{blue!6}
Punctum-MiniCPM-SFT & 12.84 & 1.10 & 0.98 & 7.41 & 17.05 \\
\rowcolor{blue!6}
Punctum3-Omni-SFT & \textbf{33.35} & 3.07 & \textbf{3.50} & \textbf{22.13} & 33.17 \\
\midrule
%\rowcolor{gray!15}
%\multicolumn{6}{@{}l}{\textit{PunctumOmni models (RL)}} \\
\rowcolor{blue!6}
Punctum2.5-Omni-RL & 19.19 & \underline{4.83} & 0.87 & 15.25 & 31.71 \\
\rowcolor{blue!6}
Punctum2.5-Omni-SFT+RL & 22.32 & \textbf{4.85} & 1.41 & 19.41 & \textbf{38.02} \\
\bottomrule
\end{tabular}%
}
\end{table}

\Cref{tab:accuracy-benchmarks} assesses answer accuracy on Daily-Omni~\cite{zhou2025dailyomni}, WorldSense~\cite{hong2026worldsense}, OmniVideoBench~\cite{li2026omnivideobench}, FutureOmni~\cite{chen2026futureomni}, JointAVBench~\cite{chao2026jointavbench}, OmniVideo-Test~\cite{cai2026omnivideo100k}, LVOmniBench~\cite{tao2026lvomnibench}, AVUT (AV-Human)~\cite{yang2025avut}, VALOR32K-AVQA v2~\cite{riahi2025valor32k}, MMOU (Test-Mini)~\cite{goel2026mmou}, and EVA-Omni~\cite{hu2026evaomni}, together with our PunctumOmni-Bench. These benchmarks vary in their numbers of answer choices: MMOU uses ten options, EVA-Omni typically uses eight, and some FutureOmni questions contain six, providing evaluation beyond the four-option MCQs used in our training data. Several benchmarks, including LVOmniBench and MMOU, contain videos exceeding our training data’s ten-minute maximum, allowing us to assess transfer to longer audiovisual contexts.

Punctum3-Omni-SFT achieves the highest overall average, reaching 56.53\% compared with 54.57\% for its base model. The Qwen2.5-Omni variants—SFT, direct RL, and SFT+RL—also outperform their base model on average. These improvements persist when PunctumOmni-Bench is excluded: external-benchmark averages increase by 1.10–3.18 pp for the Qwen2.5-Omni variants and 0.62 pp for Punctum3-Omni-SFT over their corresponding base models. 

Transfer is nevertheless uneven across models and benchmarks. Punctum2.5-Omni-SFT improves performance on Daily-Omni, WorldSense, OmniVideoBench, FutureOmni, OmniVideo-Test, and AVUT, but loses accuracy on several other benchmarks, particularly MMOU. Punctum3-Omni-SFT likewise improves on some benchmarks while showing smaller declines elsewhere. Thus, the substantial grounding improvements in \cref{tab:punctumomni-main,tab:grounding-benchmarks} do not imply uniformly improved answer accuracy. These trade-offs may partly reflect the evidence-before-answer objective described in \cref{sec:Models}: the evidence sequence typically contains more tokens than the answer letter and therefore contributes more terms to the token-level SFT loss (\cref{eq:crossentropy}).

RL after SFT further improves Punctum2.5-Omni-SFT’s average, with gains on eight external benchmarks, although accuracy decreases on the remaining three. Together, these findings support PunctumOmni’s value for training grounded omni-MLLMs while highlighting the importance of preserving answer accuracy across diverse benchmarks. Furthermore, PunctumOmni training supports transfer beyond the training data’s answer-option count and video-duration range, although gains remain benchmark-dependent. Punctum3-Omni-SFT shows the strongest long-video performance among our SFT models, improving on MMOU while largely retaining its base model’s LVOmniBench accuracy. 

Notably, across \cref{tab:punctumomni-main,tab:grounding-benchmarks,tab:accuracy-benchmarks}, MiniCPM maintains comparatively strong answer accuracy after SFT but exhibits smaller grounding gains than the Qwen models, suggesting that it benefits less from temporal evidence supervision.

\begin{table*}[t]
\centering\scriptsize
\setlength{\tabcolsep}{3pt}
\caption{Answer accuracy on external omni benchmarks and our PunctumOmni-Bench (\%). \(\dagger\) marks our evaluations; unmarked baseline scores are taken from the corresponding model or benchmark publications. $\ddagger$ marks scores from other publications~\cite{cai2026omnivideo100k,cui2026minicpmo45}. Selected scores reported in the OmniVideo-100K~\cite{cai2026omnivideo100k} paper use only videos lasting at most five minutes. Avg. equally weights all benchmarks.}
\label{tab:accuracy-benchmarks}
\resizebox{\textwidth}{!}{%
\begin{tabular}{@{}lcccccccccccc|c@{}}
\toprule
Model & \shortstack{Daily-\\Omni~\cite{zhou2025dailyomni}} & \shortstack{World\\Sense~\cite{hong2026worldsense}} & \shortstack{OmniVideo\\Bench~\cite{li2026omnivideobench}} & \shortstack{Future\\Omni~\cite{chen2026futureomni}} & \shortstack{JointAV\\Bench~\cite{chao2026jointavbench}} & \shortstack{OmniVideo-\\Test~\cite{cai2026omnivideo100k}} & \shortstack{LVOmni\\Bench~\cite{tao2026lvomnibench}} & \shortstack{AVUT\\~\cite{yang2025avut}} & \shortstack{VALOR32K-\\AVQA v2~\cite{riahi2025valor32k}} & \shortstack{MMOU\\~\cite{goel2026mmou}} & \shortstack{EVA-\\Omni~\cite{hu2026evaomni}} & \shortstack{PunctumOmni-\\Bench} & Avg. \\
\midrule
ChronusOmni~\cite{chen2026chronusomni} & 74.85\rlap{$^{\dagger}$} & 49.09\rlap{$^{\dagger}$} & 37.00\rlap{$^{\dagger}$} & 49.71\rlap{$^{\dagger}$} & 54.78\rlap{$^{\dagger}$} & 53.66\rlap{$^{\dagger}$} & 36.69\rlap{$^{\dagger}$} & 72.15\rlap{$^{\dagger}$} & 77.11\rlap{$^{\dagger}$} & 40.29\rlap{$^{\dagger}$} & 21.13\rlap{$^{\dagger}$} & 53.83 & 51.69 \\
OmniAgent~\cite{xing2026omniagent} & 64.80 & 47.20 & 37.10 & 47.78\rlap{$^{\dagger}$} & 54.11\rlap{$^{\dagger}$} & 47.72\rlap{$^{\dagger}$} & 38.26\rlap{$^{\dagger}$} & 66.61\rlap{$^{\dagger}$} & 66.72\rlap{$^{\dagger}$} & 32.73\rlap{$^{\dagger}$} & 23.27\rlap{$^{\dagger}$} & 53.19 & 48.29 \\
OmniVideo~\cite{cai2026omnivideo100k} & 69.84 & 48.58\rlap{$^{\dagger}$} & 39.88 & 55.00 & 60.75 & 60.59 & 33.83\rlap{$^{\dagger}$} & 64.99\rlap{$^{\dagger}$} & 66.77\rlap{$^{\dagger}$} & 57.05\rlap{$^{\dagger}$} & 23.86\rlap{$^{\dagger}$} & 60.20 & 53.44 \\
Qwen2.5-Omni~\cite{xu2025qwen25omni} & 62.07 & 45.40 & 29.30 & 47.48 & 56.50 & 42.77 & 32.00 & 64.99\rlap{$^{\dagger}$} & 71.90\rlap{$^{\dagger}$} & 36.08\rlap{$^{\dagger}$} & 16.40 & 48.09 & 46.08 \\
MiniCPM-o-4.5~\cite{cui2026minicpmo45} & 80.20 & 55.70 & 34.70\rlap{$^{\dagger}$} & 56.10 & 60.00 & 55.25 & 34.80 & 78.60 & 76.57\rlap{$^{\dagger}$} & 32.77\rlap{$^{\dagger}$} & 27.17\rlap{$^{\dagger}$} & 63.52 & \underline{54.62} \\
Uni-MoE-2.0-Omni~\cite{li2025unimoe20omni} & 64.33\rlap{$^{\ddagger}$} & 44.70 & 35.10 & 52.81\rlap{$^{\ddagger}$} & 57.55\rlap{$^{\ddagger}$} & 46.93 & 33.53\rlap{$^{\dagger}$} & 68.11\rlap{$^{\dagger}$} & 74.97\rlap{$^{\dagger}$} & 32.17\rlap{$^{\dagger}$} & 19.67\rlap{$^{\dagger}$} & 52.04 & 48.49 \\
Qwen3-Omni~\cite{xu2025qwen3omni} & 71.85 & 54.00 & 38.40 & 53.05 & 63.60 & 49.70 & 35.80 & 74.20\rlap{$^{\ddagger}$} & 77.21\rlap{$^{\dagger}$} & 54.10 & 25.20 & 57.78 & 54.57 \\
\midrule
\rowcolor{blue!6}
Punctum2.5-Omni-SFT & 71.51 & 48.27 & 34.40 & 51.74 & 55.03 & 45.15 & 28.99 & 67.13 & 71.65 & 28.04 & 15.09 & 67.35 & 48.70 \\
\rowcolor{blue!6}
Punctum-MiniCPM-SFT & 80.53 & 52.36 & 37.70 & 54.84 & 57.88 & 55.45 & 10.65 & 74.05 & 74.54 & 35.82 & 20.06 & 71.30 & 52.10 \\
\rowcolor{blue!6}
Punctum3-Omni-SFT & 76.94 & 53.06 & 38.20 & 56.00 & 62.13 & 52.48 & 34.91 & 74.16 & 76.66 & 56.95 & 22.49 & 74.36 & \textbf{56.53} \\
\midrule
\rowcolor{blue!6}
Punctum2.5-Omni-RL & 65.41 & 49.27 & 33.30 & 49.32 & 55.38 & 43.56 & 33.43 & 66.61 & 72.95 & 42.77 & 12.66 & 54.46 & 48.26 \\
\rowcolor{blue!6}
Punctum2.5-Omni-SFT+RL & 70.51 & 48.71 & 36.50 & 54.16 & 55.80 & 45.74 & 31.46 & 68.28 & 71.23 & 43.70 & 13.83 & 67.60 & 50.63 \\
\bottomrule
\end{tabular}%
}
\end{table*}

\begin{figure}[bb]
  \centering
  \begin{minipage}[b]{0.56\linewidth}
    \centering
    \includegraphics[width=\linewidth]{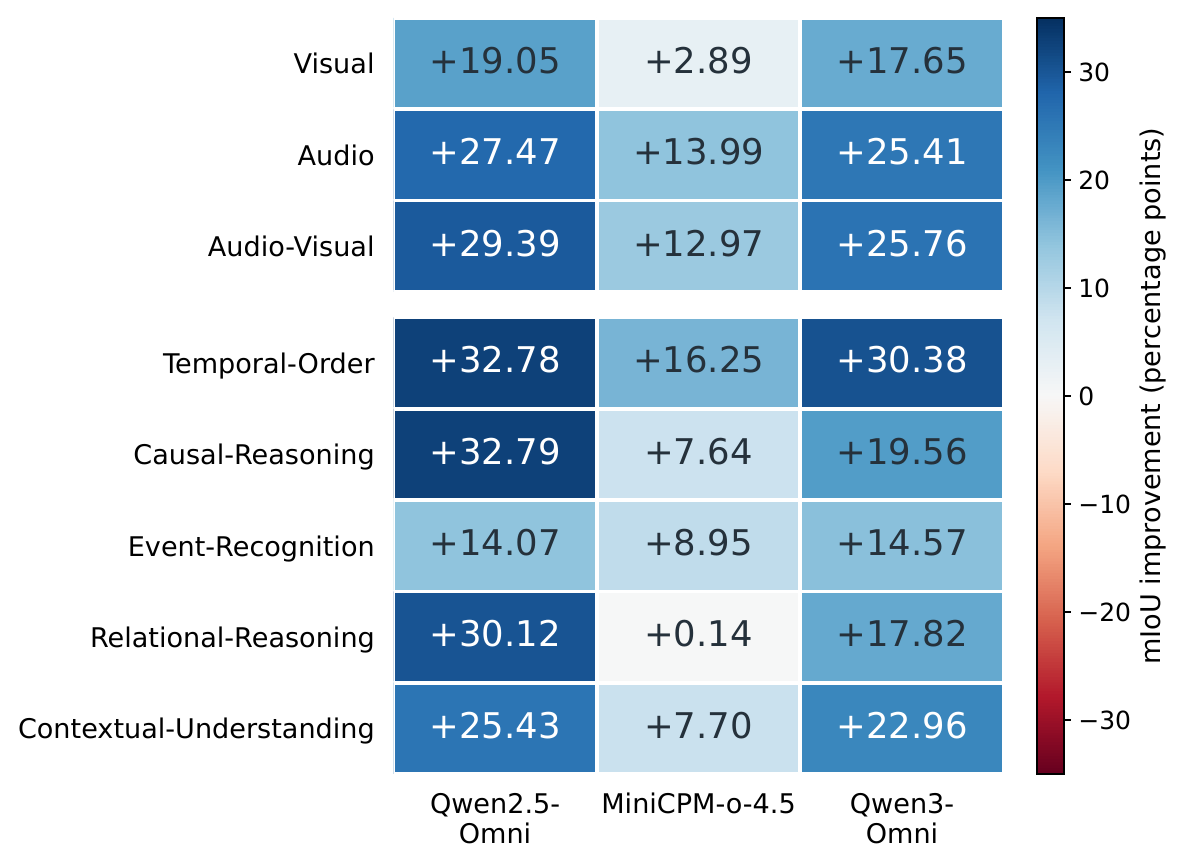}
    \par\smallskip
    \phantomsubcaption\label{fig:heatmap}
    {\small (a)}
  \end{minipage}\hfill
  \begin{minipage}[b]{0.42\linewidth}
    \centering
    \includegraphics[width=\linewidth]{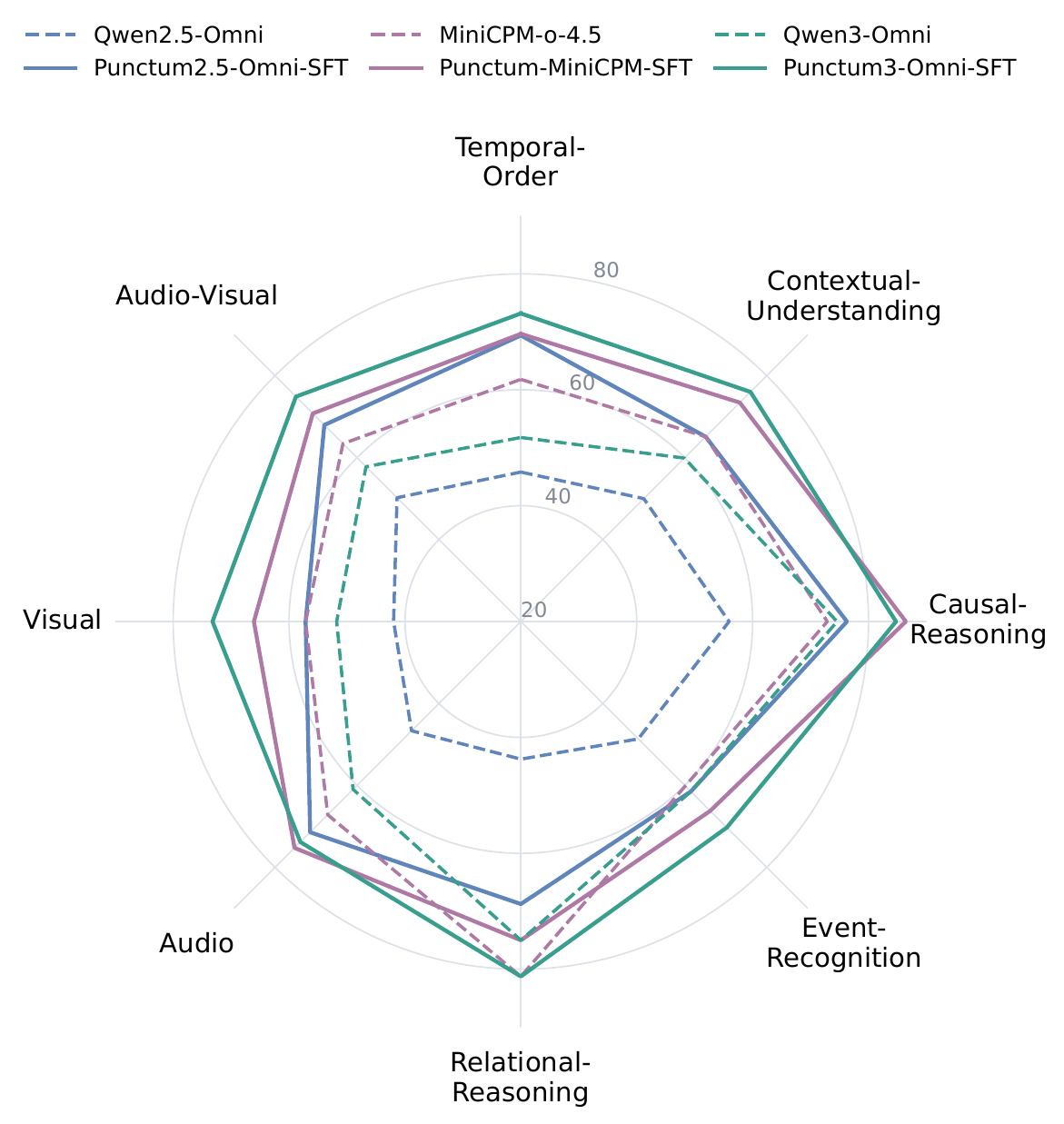}
    \par\smallskip
    \phantomsubcaption\label{fig:radar}
    {\small (b)}
  \end{minipage}
  \caption{Performance breakdown by modality and question type from base to SFT models on PunctumOmni-Bench. (a) Temporal grounding improvement. (b) Answer accuracy.}
  \label{fig:category-analysis}
\end{figure}

\subsection{Performance breakdown}
\Cref{fig:heatmap} shows consistent grounding improvements after SFT across all modality groups (Visual, Audio, and Audio-Visual) and question types. The largest gains occur in the Qwen families, particularly for \textit{Temporal-Order} and \textit{Causal-Reasoning} in Qwen2.5-Omni and \textit{Temporal-Order} in Qwen3-Omni, indicating improved temporal grounding of evidence supporting event sequences and causal relationships. Both families also show larger gains on Audio and Audio-Visual questions than on Visual questions, suggesting that the larger proportion of audio-dependent training examples contributes to stronger grounding gains in these modalities. MiniCPM improves throughout, but its grounding gains are smaller than those of both Qwen models across all question types and modality groups. % suggesting that it benefits less from the same grounding supervision.

The accuracy breakdown in \cref{fig:radar} complements these findings. Among the compared models, Punctum3-Omni-SFT leads on \textit{Temporal-Order}, \textit{Contextual-Understanding}, \textit{Event-Recognition}, and \textit{Relational-Reasoning}, while Punctum-MiniCPM-SFT achieves the highest \textit{Causal-Reasoning} accuracy despite its smaller grounding gains. This contrast highlights MiniCPM’s stronger answering performance relative to its ability to ground supporting evidence, consistent with the results in \cref{tab:punctumomni-main,tab:grounding-benchmarks,tab:accuracy-benchmarks}. All three SFT models outperform their bases across Audio, Visual, and Audio-Visual questions. %, with Punctum3-Omni-SFT showing particularly balanced performance across these modality groups.

In \cref{tab:evaomni-grounded-breakdown}, we further evaluate the Punctum2.5-Omni variants on EVA-Omni~\cite{hu2026evaomni}. Unlike the answer-weighted average audio/visual IoU (Mean) in \cref{tab:grounding-benchmarks}, Coverage Grounded (C.G.) score measures evidence hit rates, $\mathrm{C.G.}=s/2\cdot(E_a+E_v)$, while Bottleneck Grounded (B.G.) score measures localization in the weaker modality, $\mathrm{B.G.}=s\cdot\min(\mathrm{IoU}_a,\mathrm{IoU}_v)$. Here, $s\in\{0,1\}$ indicates answer correctness, and $E_a=N_a^{\mathrm{hit}}/N_a$ and $E_v=N_v^{\mathrm{hit}}/N_v$, where $N_a$ and $N_v$ count annotated audio and visual evidence segments, respectively, and each segment is counted as a hit if it has positive-duration overlap with at least one prediction in the same modality. Scores are averaged over questions. C.G. rewards broad evidence coverage without directly penalizing imprecise boundaries, whereas B.G. requires accurate temporal localization in both modalities.

\Cref{tab:evaomni-grounded-breakdown} shows that SFT substantially improves both overall scores over the base model. RL following SFT further increases C.G. but slightly reduces B.G., revealing a trade-off between answer-weighted evidence coverage and localization in the weaker modality. Importantly, on the challenging 83-question multi-hop reasoning subset, which requires connecting evidence across multiple reasoning steps, both metrics improve successively after SFT and RL. %These gains support the transfer of grounded reasoning to an external benchmark, although the low absolute scores show that grounded multi-hop reasoning remains challenging.

\begin{table}[t]
\centering\small
\setlength{\tabcolsep}{4pt}
\caption{Grounded evaluation on EVA-Omni~\cite{hu2026evaomni} (\%). $\dagger$ marks published overall base scores; remaining scores are our evaluations. Multi-hop includes 83 reasoning questions.}
\label{tab:evaomni-grounded-breakdown}
\resizebox{\linewidth}{!}{%
\begin{tabular}{@{}lcccc@{}}
\toprule
& \multicolumn{2}{c}{Overall} & \multicolumn{2}{c}{Multi-hop} \\
\cmidrule(lr){2-3}\cmidrule(l){4-5}
Model & C.G. $\uparrow$ & B.G. $\uparrow$ & C.G. $\uparrow$ & B.G. $\uparrow$ \\
\midrule
Qwen2.5-Omni & 0.80\rlap{$^{\dagger}_{\textcolor{gray}{\scriptscriptstyle 1.31}}$} & 0.30\rlap{$^{\dagger}_{\textcolor{gray}{\scriptscriptstyle 0.27}}$} & 0.50 & 0.00 \\
\rowcolor{blue!6}
Punctum2.5-Omni-SFT & 7.38 & \textbf{1.34} & 2.11 & 0.31 \\
\rowcolor{blue!6}
Punctum2.5-Omni-SFT+RL & \textbf{9.31} & 1.06 & \textbf{3.31} & \textbf{0.94} \\
\bottomrule
\end{tabular}%
}
\par\smallskip
\begin{minipage}{\linewidth}
\tiny
Our overall base scores, shown as gray subscripts, reuse one predicted interval for audio and visual evidence, whereas published scores ($\dagger$) use separately predicted audio and visual evidence.
\end{minipage}
\end{table}

\subsection{Impact of input modality}
\label{modality}

\begin{figure*}[t]
\centering
\includegraphics[width=0.9\textwidth]{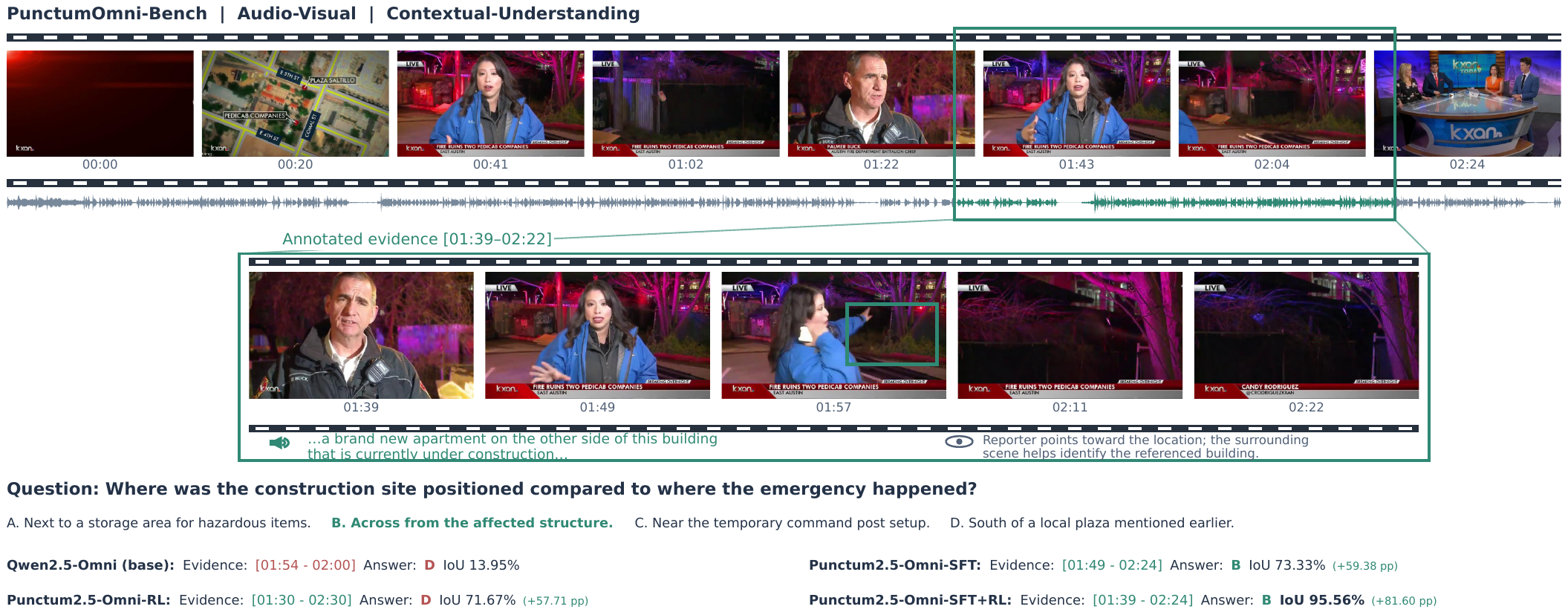}
\caption{Qualitative comparison on an Audio-Visual Contextual-Understanding question from PunctumOmni-Bench, illustrating that improved evidence overlap does not necessarily ensure correct reasoning.}
\label{fig:qualitative-contextual}
\end{figure*}

\Cref{tab:qwen25-input-modality} shows that SFT improves all three metrics with video-only, audio-only, and audiovisual input across all question-modality groups. On Audio-Visual questions, audiovisual input yields the strongest SFT performance, exceeding the stronger single-modality (Audio) input by 5.20 pp in accuracy, 7.55 in mIoU, and 9.09 in Joint@0.5. This advantage is substantially larger than for the base model, indicating that SFT strengthens the benefit of combining audio and visual evidence.

The base model shows little benefit from adding audio to video for joint answering and grounding: Joint@0.5 remains unchanged within each question group, while mIoU decreases from 12.48\% to 9.57\% on Visual questions and remains nearly unchanged on Audio-Visual questions. After SFT, adding audio increases Joint@0.5 from 10.71\% to 16.07\% on Visual questions, from 10.95\% to 24.76\% on Audio questions, and from 15.37\% to 27.49\% on Audio-Visual questions. For single-modality questions, mIoU is also higher with the relevant input than with the opposite modality. Audio+Video input achieves the highest mIoU and Joint@0.5 across all groups after SFT. Answer accuracy is less consistent: audio-only input achieves the highest accuracy on Visual questions despite substantially lower mIoU and Joint@0.5. This contrast highlights why answer correctness alone is insufficient to establish whether predictions are supported by the relevant temporal evidence.

\begin{table}[t]
\centering\small
\setlength{\tabcolsep}{7pt}
\renewcommand{\arraystretch}{1.35}
\caption{Impact of input modality on Qwen2.5-Omni across question-modality groups. Main values are SFT scores (\%); gray subscripts report the corresponding base scores.}
\label{tab:qwen25-input-modality}
\resizebox{\linewidth}{!}{%
\begin{tabular}{@{}l*{9}{c}@{}}
\toprule
Modality input & \multicolumn{3}{c}{Visual questions} & \multicolumn{3}{c}{Audio questions} & \multicolumn{3}{c}{Audio-Visual questions} \\
\cmidrule(lr){2-4}\cmidrule(lr){5-7}\cmidrule(l){8-10}
& Accuracy & mIoU & Joint@0.5 & Accuracy & mIoU & Joint@0.5 & Accuracy & mIoU & Joint@0.5 \\
\midrule
Video only & 56.25\rlap{$_{\textcolor{gray}{\scriptscriptstyle 35.71}}$} & 23.55\rlap{$_{\textcolor{gray}{\scriptscriptstyle 12.48}}$} & 10.71\rlap{$_{\textcolor{gray}{\scriptscriptstyle 1.79}}$} & 59.05\rlap{$_{\textcolor{gray}{\scriptscriptstyle 39.05}}$} & 23.13\rlap{$_{\textcolor{gray}{\scriptscriptstyle 6.00}}$} & 10.95\rlap{$_{\textcolor{gray}{\scriptscriptstyle 1.90}}$} & 61.47\rlap{$_{\textcolor{gray}{\scriptscriptstyle 45.67}}$} & 27.02\rlap{$_{\textcolor{gray}{\scriptscriptstyle 7.94}}$} & 15.37\rlap{$_{\textcolor{gray}{\scriptscriptstyle 3.68}}$} \\
Audio only & 58.93\rlap{$_{\textcolor{gray}{\scriptscriptstyle 33.93}}$} & 13.20\rlap{$_{\textcolor{gray}{\scriptscriptstyle 7.28}}$} & 5.36\rlap{$_{\textcolor{gray}{\scriptscriptstyle 0.00}}$} & 67.62\rlap{$_{\textcolor{gray}{\scriptscriptstyle 47.62}}$} & 28.04\rlap{$_{\textcolor{gray}{\scriptscriptstyle 8.18}}$} & 15.71\rlap{$_{\textcolor{gray}{\scriptscriptstyle 2.38}}$} & 62.77\rlap{$_{\textcolor{gray}{\scriptscriptstyle 48.05}}$} & 29.68\rlap{$_{\textcolor{gray}{\scriptscriptstyle 7.60}}$} & 18.40\rlap{$_{\textcolor{gray}{\scriptscriptstyle 2.16}}$} \\
Audio + Video & 57.14\rlap{$_{\textcolor{gray}{\scriptscriptstyle 41.96}}$} & 28.62\rlap{$_{\textcolor{gray}{\scriptscriptstyle 9.57}}$} & 16.07\rlap{$_{\textcolor{gray}{\scriptscriptstyle 1.79}}$} & 71.43\rlap{$_{\textcolor{gray}{\scriptscriptstyle 46.67}}$} & 35.30\rlap{$_{\textcolor{gray}{\scriptscriptstyle 7.83}}$} & 24.76\rlap{$_{\textcolor{gray}{\scriptscriptstyle 1.90}}$} & 67.97\rlap{$_{\textcolor{gray}{\scriptscriptstyle 50.22}}$} & 37.23\rlap{$_{\textcolor{gray}{\scriptscriptstyle 7.84}}$} & 27.49\rlap{$_{\textcolor{gray}{\scriptscriptstyle 3.68}}$} \\
\bottomrule
\end{tabular}%
}
\end{table}

\subsection{Qualitative comparison}
\label{qualitative}
\Cref{fig:qualitative-contextual} illustrates how training improves grounded audiovisual reasoning. The question connects the reporter’s spatial description with her pointing gesture. The base model selects the incorrect answer and predicts a short evidence interval with only 13.95\% IoU. SFT corrects the answer and increases evidence IoU to 73.33\%, while RL following SFT further refines the interval to 95.56\% IoU. Direct RL improves evidence overlap to 71.67\% but retains the incorrect answer, illustrating that stronger temporal evidence grounding alone does not ensure answer correctness. This example qualitatively highlights the complementary benefits of SFT and subsequent RL for producing correct answers supported by precise temporal evidence. Additional experimental and ablation results are provided in the supplementary material.

\section{Conclusions}
\label{conclusions}

We developed PunctumOmni, a dataset constructed using open-weight models for audiovisual question answering with temporal evidence, together with PunctumOmni-Bench, a challenging benchmark that jointly evaluates answer correctness and supporting temporal evidence in omni-MLLMs. Using this dataset, we further implemented PunctumOmni models through SFT of Qwen2.5-Omni, Qwen3-Omni, and MiniCPM-o-4.5, with additional RL experiments on Qwen2.5-Omni. Our results demonstrated that training on PunctumOmni substantially improves temporal evidence grounding in omni-MLLMs, with benefits extending to external benchmarks. These improvements varied across model families: Qwen models showed stronger grounding gains, whereas MiniCPM exhibited comparatively strong answering performance but smaller grounding gains. RL following SFT further strengthened grounding and joint answer--evidence performance.

Extensive benchmarking revealed a persistent gap between answering questions correctly and providing accurate supporting evidence in both open- and closed-source omni-MLLMs. %PunctumOmni-Bench remains challenging, with the best evaluated model achieving only 27.81\% Joint@0.5. 
External evaluations also demonstrated transfer beyond the training setting, including benchmarks with more answer options and longer videos, although answer-accuracy gains are not uniform. Moreover, input-modality analysis exposed that SFT strengthens the benefit of combining audio and visual information for grounded answering, including on questions annotated as requiring only single modality. In conclusion, these findings established PunctumOmni as a resource for training and evaluating grounded omni-MLLMs in the evidence-before-answer fashion. Future work will explore mixing PunctumOmni dataset with QA datasets and increasing single-modality supervision to improve generalization.

{
    \small
    \bibliographystyle{ieeenat_fullname}
    \bibliography{main}
}

%\clearpage
%{
%    \small
%    \bibliographystyle{ieeenat_fullname}
%    \bibliography{main}
%}
\end{document}